%% file: main.tex
\RequirePackage{xcolor}
\documentclass[journal,twoside,web]{ieeecolor}
\usepackage{generic}
\usepackage{cite}
\usepackage{etoolbox}
\usepackage{placeins}
\usepackage{amsmath,amssymb,amsfonts}
\usepackage{graphicx}
\usepackage{booktabs}
\usepackage{xcolor,colortbl}
\usepackage{multirow}
\usepackage{array}
\usepackage{url}
\usepackage{hyperref}
\hypersetup{hidelinks}

\patchcmd{\subsubsection}
  {0ex plus 0.1ex minus 0.1ex}
  {3pt plus 0.5pt minus 1pt}
  {}{\PackageWarning{TMI}{Subsubsection spacing patch failed}}
\makeatletter
\patchcmd{\thebibliography}
  {\itemsep 0pt plus pt\relax}
  {\itemsep 0pt plus 0pt\relax}
  {}{}
\patchcmd{\@maketitle}{\@author\centerline\@specialpapernotice\par}
  {\@author\par\@specialpapernotice\par}{}{}
\patchcmd{\@maketitle}{\@author\centerline\@specialpapernotice\par}
  {\@author\par\@specialpapernotice\par}{}{}
\let\NAT@parse\undefined
\makeatother

\title{Neurodegenerative Medication
Recommendation via Knowledge-Guided
Stepwise Optimization}

\author{Yiyang Chen, Siyuan Du, Yanfeng Wang, Ya Zhang, and Jiangchao Yao%
\thanks{Ms.~Chen is with the SJTU-ParisTech Elite Institute of Technology, Shanghai Jiao Tong University, Shanghai, China (e-mail: evalia@sjtu.edu.cn).}%
\thanks{S.~Du is with the School of Computer Science, Fudan University.}%
\thanks{Y.~Wang and Ya Zhang are with the School of Artificial Intelligence, Shanghai Jiao Tong University.}%
\thanks{J.~Yao is with the Cooperative Medianet Innovation Center (CMIC), Shanghai Jiao Tong University. He is also affiliated with the School of Artificial Intelligence, Shanghai Jiao Tong University.}%
\thanks{\textit{Corresponding author:} J.~Yao (sunarker@sjtu.edu.cn).}}

\begin{document}
\bstctlcite{IEEEexample:BSTcontrol}
\maketitle

\begin{abstract}
Adapting medication regimens to the evolving needs of patients with neurodegenerative diseases remains challenging. Existing approaches primarily predict medication combinations, while the integration of disease-specific medical knowledge into sequential prescription revision remains less explored. To address these limitations, we propose Stepwise Credit for Optimizing Regimen Edits (SCORE), a knowledge-guided reinforcement learning framework that integrates longitudinal patient representations with disease-specific medical knowledge to enable state-dependent prescription revision through explicit medication editing. We further develop Stepwise Group Relative Policy Optimization (Stepwise GRPO), which combines trajectory-level evaluation with fine-grained feedback on individual medication edits to improve credit assignment. Experiments on PPMI, NACC, and ADNI show that SCORE outperforms 18 representative baselines, improving Jaccard similarity over the strongest baseline in each cohort by 1.95--2.31 percentage points under balanced evaluation and 3.08--12.45 percentage points under exact-next-change evaluation. Ablation studies demonstrate the contributions of knowledge enhancement, structured prescription revision, and stepwise optimization. Further analyses characterize the trade-off between prescription agreement and predicted drug--drug interaction rates.
\end{abstract}


\input{sections/intro_v3}
\input{sections/related_work_v2}
\input{sections/method_v6}

\input{sections/experiments_v3}

~
\input{sections/conclusion}

\FloatBarrier
\def\refname{References}
\patchcmd{\thebibliography}{\section*{\color{black}}}{\par\addvspace{4.5ex}\section*{\refname}}{}{}
\bibliographystyle{IEEEtran}
\bibliography{references}
\end{document}

%% file: sections/intro_v3.tex
\section{Introduction}
\label{sec:introduction}

\suppressfloats[t]
\begin{figure}[t]
    \centering
    \includegraphics[width=\columnwidth]{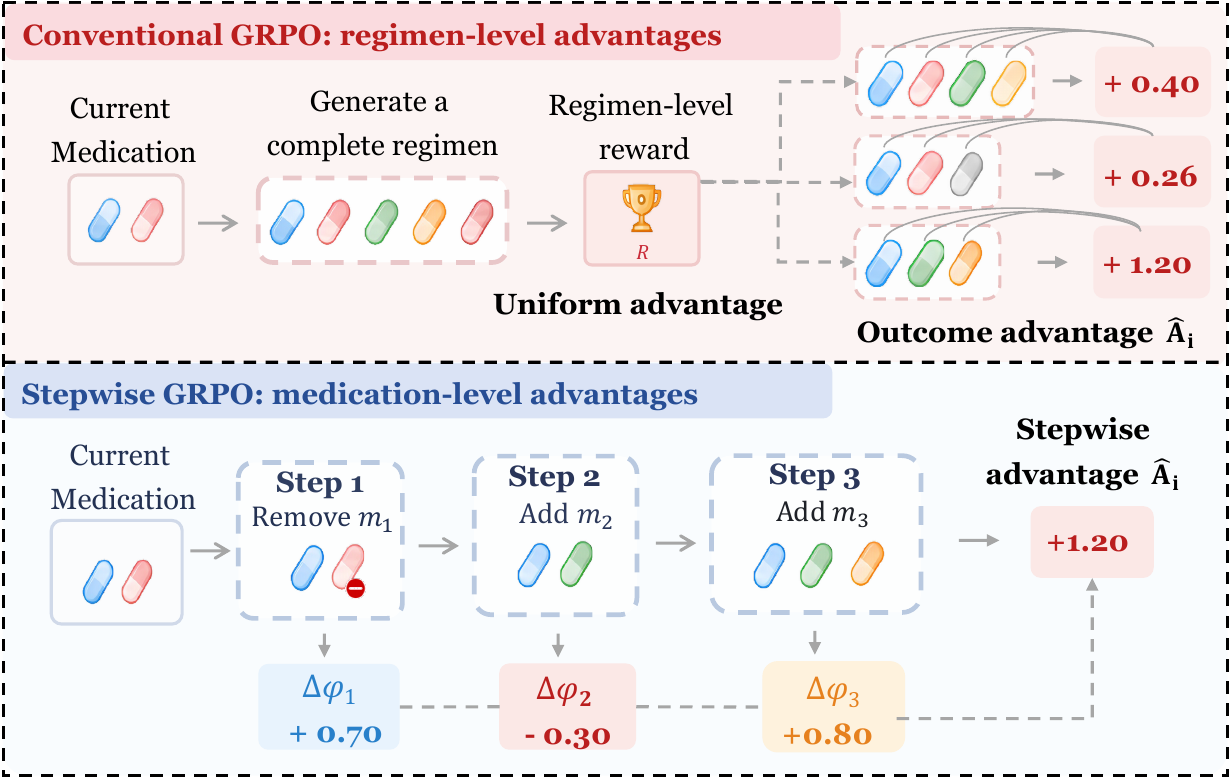}
    \caption{Comparison of conventional and stepwise GRPO for prescription revision. Conventional GRPO assigns a shared trajectory-level advantage, whereas Stepwise GRPO additionally evaluates individual edits through successive prescription states.}
    \label{fig:grpo_prescription_edits}
\end{figure}

Long-term management of neurodegenerative diseases requires continuous treatment adjustment as clinical conditions evolve. Parkinson's disease (PD) and Alzheimer's disease (AD) exhibit substantial heterogeneity in disease progression~\cite{su2024pace,winalai2026adni} and treatment responses~\cite{du2026predicting,lista2023response}. For patients with PD experiencing motor fluctuations during levodopa therapy, entacapone may be added to improve motor symptom control~\cite{pringsheim2021pd,rinne1998entacapone,debie2025motorfluctuations}. Similarly, memantine may be added to an existing acetylcholinesterase inhibitor regimen in patients with AD, depending on disease severity and current treatment~\cite{nice2018ng97,tariot2004memantine,howard2012donepezilmemantine}. Such decisions require balancing individual treatment needs against potential drug--drug interactions (DDIs)~\cite{muller2017safety}, highlighting the need for accurate and safety-aware longitudinal medication recommendation.

Existing AI-based medication recommendation methods have explored medication association modeling, longitudinal patient representation, and knowledge-guided prediction from electronic health records. Some approaches learn medication co-occurrence patterns and frame recommendation as multilabel prediction~\cite{shang2019gamenet,yang2021safedrug}, treating each medication as a prediction target and optimizing the recommended set. Others incorporate longitudinal patient records to capture temporal dependencies and changes in treatment needs~\cite{yang2021micron,wu2022cognet,du2025subrec}, representing patient trajectories beyond a single encounter. Knowledge-aware methods further leverage drug properties and interaction information~\cite{yang2023molerec,chen2023carmen}, introducing pharmacological relations to improve recommendation accuracy and safety. Together, these directions advance predictive modeling, temporal representation, and pharmacological awareness, but are generally developed as medication-set recommendation frameworks. Despite these advances, integrating disease-specific medical knowledge with patient-specific clinical context remains challenging. Moreover, most existing approaches predict future medication sets, leaving the sequence of decisions underlying prescription changes implicit.

The challenge is to model sequential, state-dependent edits rather than predict the final medication set in one step. Suppose memantine is added to donepezil. Predicting either drug alone yields a Jaccard similarity of 0.5. Donepezil alone misses the addition, whereas memantine alone implies an incorrect removal. Each edit changes the current regimen and affects subsequent decisions and potential DDI risks. Trajectory-level rewards may obscure individual edit contributions~\cite{shao2024deepseekmath}. Effective revision requires clinically grounded evaluation of evolving prescription states and finer-grained feedback for sequential decisions.

To address this challenge, we propose Stepwise Credit for Optimizing Regimen Edits (SCORE), a knowledge-guided framework that integrates longitudinal representations of a sequence of patient visits, patient-specific clinical context, and disease-specific medical knowledge for prescription revision. From the current prescription, it performs \texttt{ADD}, \texttt{REMOVE}, and \texttt{STOP} actions, updating the state after each edit to predict the medication set at the first subsequent visit with a recorded prescription change. We further develop Stepwise GRPO, extending fine-grained medication recommendation~\cite{flame2025} to sequential revision by combining trajectory-level advantages with utility differences between consecutive prescription states for edit-level feedback. The main contributions of this work are summarized in the following three aspects:
\begin{itemize}
    \item We propose SCORE, a knowledge-enhanced structured reinforcement learning framework integrating longitudinal patient modeling, disease-specific medical knowledge, and state-dependent prescription revision.

    \item We develop Stepwise GRPO, which combines trajectory-level advantages with action-level feedback to improve credit assignment in sequential prescription revision.

    \item We evaluate SCORE across three longitudinal neurodegenerative disease cohorts, examining prescription accuracy, directional medication revisions, and potential DDI risks across clinical populations and evaluation settings.
\end{itemize}

%% file: sections/related_work_v2.tex
\section{Related Work}
\label{sec:related_work}

\subsection{Longitudinal Medication Recommendation}

Early approaches predict medication sets from clinical features using logistic regression (LR) or ensemble classifier chains (ECC)~\cite{read2011classifierchains}, while COPY carries the current prescription forward. Longitudinal models use prior visits to capture both treatment continuity and changes in a patient's clinical status. RETAIN weighs past observations through reverse-time attention~\cite{choi2016retain}, and GAMENet combines patient histories with medication graphs~\cite{shang2019gamenet}. MICRON learns residual medication changes between visits~\cite{yang2021micron}, COGNet selectively reuses previous medications during generation~\cite{wu2022cognet}, and ACDNet uses attention for collaborative recommendation~\cite{acdnet2024}.

A complementary line of work examines how relationships among drugs affect the safety of medication combinations. LEAP selects medications sequentially~\cite{zhang2017leap}, SafeDrug incorporates molecular representations and drug interaction constraints~\cite{yang2021safedrug}, and DrugRec combines causal inference with medication reconciliation~\cite{sun2022drugrec}. DGCL models clinical and drug interaction patterns~\cite{dgcl2023}, CRHP combines collaborative relation augmentation with hierarchical prescription inference~\cite{crhp2026}, and KATMed accounts for contraindications~\cite{katmed2026}. Retrieval-augmented generation further brings external medical evidence into recommendation~\cite{lewis2020rag,zhang2026pdtreatment,ren2026rag}. How patient-specific indications should guide successive additions and removals as a regimen evolves remains less explored.

\subsection{Credit Assignment in Reinforcement Learning}

Group Relative Policy Optimization (GRPO) estimates relative advantages by comparing trajectories sampled for the same input, without training a separate value model~\cite{shao2024deepseekmath}. Under outcome supervision, each action receives the same trajectory advantage, which can obscure the contributions of individual decisions~\cite{feng2025gigpo}. For example, a revision may add an indicated drug but remove one that should have been retained. If the final prescription scores above the group mean, both edits receive a positive advantage even though only the addition improves agreement with the observed prescription.

FLAME addresses credit assignment in medication recommendation by using intermediate changes in utility to guide iterative refinement of a candidate drug list~\cite{flame2025}. In longitudinal care, revision begins with the patient's existing prescription. Each edit changes which drugs remain in the regimen and how subsequent decisions satisfy patient-specific treatment rules. Stepwise GRPO therefore combines the relative advantage of the complete revision with the change in utility between consecutive prescription states. The local signal reflects how an edit affects prescription agreement, adherence to treatment rules, and interaction risk, while the trajectory advantage compares complete revisions for the same patient visit.

%% file: sections/method_v6.tex
\section{Methods}
\label{sec:methods}

\begin{figure*}[!t]
    \centering
    \includegraphics[width=0.98\textwidth]{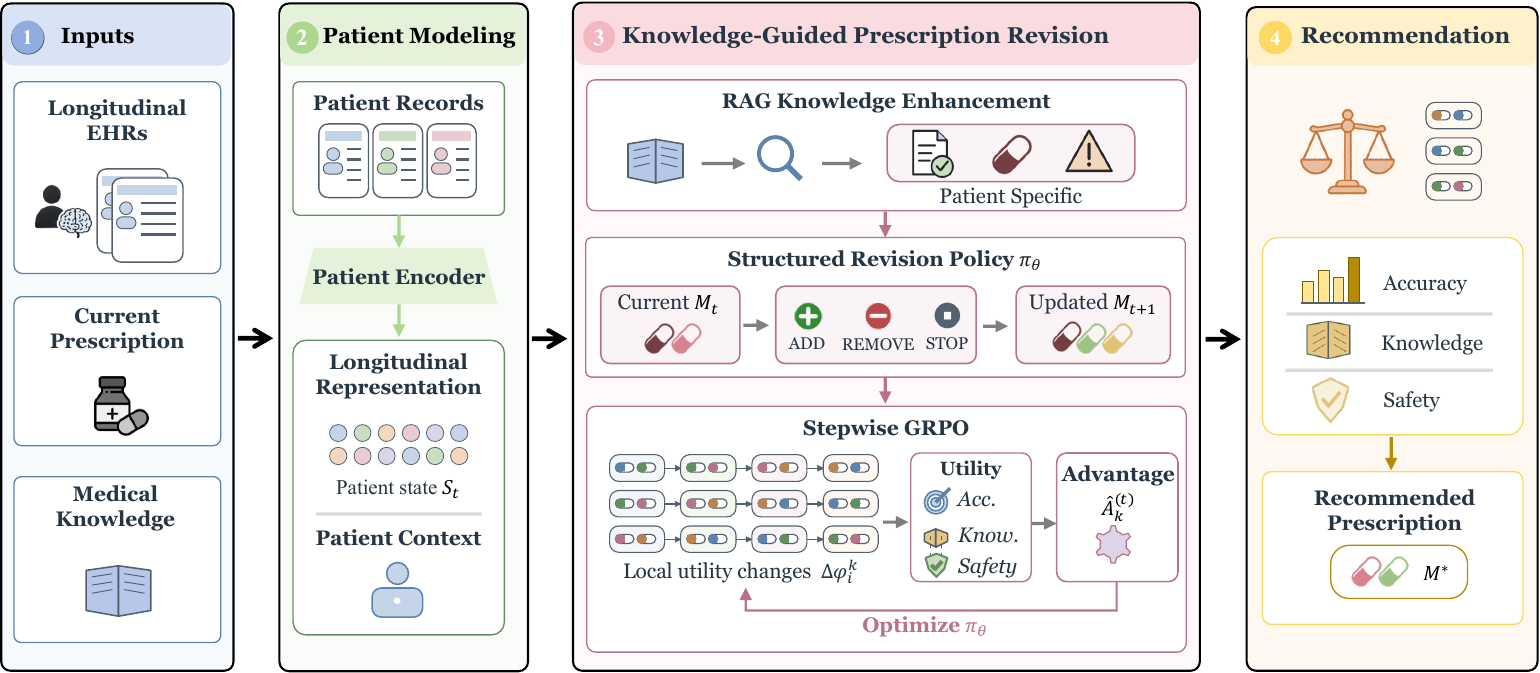}
    \caption{Overview of SCORE. The patient encoder derives a longitudinal representation from clinical observations and medication histories. Patient-specific knowledge retrieved from the medical knowledge base guides successive edits to the current prescription. During training, Stepwise GRPO assigns credit to individual edits using changes in prescription accuracy, knowledge agreement, and safety. At inference, the trained policy generates candidate regimens, which are ranked according to policy scores and medical knowledge to determine the recommended prescription $M^*$.}
    \label{fig:framework}
\end{figure*}

We first introduce the notation and formulate the longitudinal medication recommendation task. We then describe the key components of SCORE, as illustrated in Fig.~\ref{fig:framework}.

\subsection{Preliminary}
For a patient with $v$ observed visits, we represent the longitudinal electronic health records as an ordered sequence $\mathcal H_v=((\mathbf x_j,P_j))_{j=1}^{v}$, where $\mathbf x_j$ contains the demographic and clinical features available at visit $j$, and $P_j\subseteq\mathcal M$ denotes the corresponding prescription. Here, $\mathcal M$ is the cohort-specific medication vocabulary. We designate visit $v$ as the source visit and use its recorded prescription $M_0=P_v$ as the starting point for sequential prescription revision.

We construct a disease-specific knowledge base $\mathcal{K}$ 
comprising drug information, treatment rules, and DDI relationships. Drug indications and prescribing conditions are derived from clinical guidelines and drug labels, with medication entities aligned to the cohort-specific vocabulary. Each treatment rule is represented as $r=(g_r,q_r,w_r)$, where $g_r$ specifies the clinical trigger, $q_r$ defines the medication requirements and exclusions, and $w_r$ denotes a signed weight. These structured records support patient-specific retrieval and prescription evaluation. DDI relationships are encoded in a symmetric binary matrix $\mathbf D\in\{0,1\}^{|\mathcal M|\times|\mathcal M|}$, where $D_{ij}=1$ indicates a known interaction between medications $m_i$ and $m_j$.

Given $\mathcal H_v$, $M_0$, and $\mathcal K$, we aim to predict the medication set $M^*$ at the first subsequent visit with a recorded prescription change, defined as $v^+=\min\{j>v:P_j\neq P_v\}$, with $m_{\mathrm{GT}}=P_{v^+}$ as the training target. We then formulate recommendations as sequential edits to $M_0$, where $t$ and $j$ index editing steps and clinical visits, respectively.

\subsection{Framework Overview}
As illustrated in Fig.~\ref{fig:framework}, SCORE comprises patient modeling, knowledge-guided prescription revision, and medication recommendation. The patient encoder summarizes longitudinal records, while the source-visit context guides medical knowledge retrieval. The structured revision policy combines both sources of information to sequentially update the current prescription. Stepwise GRPO optimizes this policy through trajectory-level evaluation and edit-level credit assignment. At inference, the optimized policy generates candidate regimens, which are ranked to select the final prescription.

\subsection{Patient Modeling}
Given the longitudinal records $\mathcal H_v$, each visit is represented by $\mathbf z_j=[\mathbf x_j\Vert\mathbf p_j]$, where $\mathbf p_j\in\{0,1\}^{|\mathcal M|}$ is the multi-hot encoding of prescription $P_j$, and $\Vert$ denotes concatenation. We retain up to eight visits preceding and including the source visit in chronological order. Shorter histories are padded, with a binary visit mask indicating valid observations. The cohort-specific encoder integrates the resulting visit sequence into a longitudinal representation $\mathbf h_v=f_{\mathrm{enc}}(\mathcal H_v)$, summarizing the patient's clinical progression and treatment history. We retain the structured clinical attributes at the source visit as patient context $\mathbf c_v$. The longitudinal representation $\mathbf h_v$ encodes the patient's clinical and treatment history for the revision policy, while $\mathbf c_v$ guides patient-specific knowledge retrieval. Both remain fixed throughout the revision trajectory.

\subsection{Knowledge-Guided Prescription Revision}
\subsubsection{RAG Knowledge Enhancement}
Given the patient context $\mathbf c_v$ and source prescription $M_0$, the retrieval-augmented generation (RAG) module retrieves relevant medical evidence from $\mathcal K$. Medication identities and pharmacological classes guide drug information retrieval, while clinical triggers determine the applicable rule set $\mathcal R_v=\{r:g_r(\mathbf c_v,M_0)=1\}$. The retrieved evidence is organized into patient-specific knowledge cards $\mathcal E_v$ containing relevant medication information, treatment conditions, and interaction evidence. For each candidate prescription $M$, we verify whether its medication composition satisfies the requirements, concomitant treatment conditions, and exclusions specified by each applicable rule. We aggregate the signed rule contributions to compute the knowledge agreement score for prescription $M$ as
\begin{equation}
K(M)=\frac{\sum_{r\in\mathcal R_v}w_r\,\mathbb I[q_r(M)=1]}{\max(1,|\mathcal R_v|)}.
\label{eq:knowledge_score}
\end{equation}
Here, $q_r(M)$ indicates rule satisfaction, and $w_r$ determines the supportive or penalizing contribution of rule $r$. Potential interactions are identified through $\mathbf D$. For each valid action $a$, we evaluate the retrieved evidence before and after the proposed modification, yielding action-specific knowledge features $\mathbf k_t(a)=g_{\mathrm{know}}(M_t,M_t^a;\mathcal E_v)$, where $M_t^a$ denotes the prospective prescription. These features characterize changes in clinical support, rule satisfaction, and interaction risks and are updated at each editing step.

\subsubsection{Structured Revision Policy}
At editing step $t$, the decision state $s_t=(\mathbf h_v,M_0,M_t)$ comprises the longitudinal patient representation, the source prescription, and the current medication set. The policy evaluates each action $a$ in the valid action space $\mathcal A_t$. For medication $m$, the corresponding prescription transition is defined as
\begin{equation}
M_{t+1}=\begin{cases}
M_t\cup\{m\}, & a_t=\mathrm{ADD}(m),\\
M_t\setminus\{m\}, & a_t=\mathrm{REMOVE}(m),\\
M_t, & a_t=\mathrm{STOP}.
\end{cases}
\label{eq:prescription_transition}
\end{equation}
\texttt{ADD} is restricted to absent medications and \texttt{REMOVE} to existing medications. Previously edited medications are masked to prevent repeated modifications. For retrieval-augmented action scoring, the policy computes $\ell_t(a)=f_\theta(s_t,a,\mathbf k_t(a))$, where $f_\theta$ denotes the action-scoring network. For explicit rule-based guidance, the decoder adjusts the policy logit using the incremental change in knowledge agreement:
\begin{equation}
\widetilde{\ell}_t(a)=\ell_t(a)+\eta\,[K(M_{t+1})-K(M_t)],
\label{eq:action_score}
\end{equation}
where $M_{t+1}$ is the prescription obtained by applying action $a$, and $\eta$ controls the contribution of medical knowledge. A softmax over the valid action scores yields the editing distribution $\pi_\theta(\cdot\mid s_t)$. The selected action updates the prescription and determines the knowledge evaluation for the next decision. Revision terminates upon \texttt{STOP}.

\subsubsection{Stepwise GRPO}
Building on fine-grained credit assignment for medication recommendation~\cite{flame2025}, we formulate each explicit prescription edit as a decision step. As illustrated in Fig.~\ref{fig:framework}, Stepwise GRPO assigns a joint advantage to each editing decision by combining the relative quality of the complete trajectory with the incremental utility associated with the transition between consecutive prescription states.

\emph{Candidate Trajectories.} Supervised initialization encourages editing actions that reduce the discrepancy between the current prescription and $m_{\mathrm{GT}}$, with \texttt{STOP} indicating that the target has been reached. The resulting weights initialize the trainable policy $\pi_\theta$ and a fixed reference policy $\pi_{\mathrm{ref}}$. For each patient, a periodically refreshed old policy $\pi_{\theta_{\mathrm{old}}}$ samples $K$ revision trajectories from the same initial prescription $M_0$. Each trajectory $y_i=(s_{i,0},a_{i,0},\ldots,s_{i,T_i})$ comprises $T_i$ editing decisions.

\emph{Prescription State Utility.} For a state $s$ associated with prescription $M$, we define the utility as
\begin{equation}
\varphi(s)=Q(M,m_{\mathrm{GT}})+\varphi_{\mathrm{know}}(M)+\varphi_{\mathrm{safe}}(M).
\label{eq:total_utility}
\end{equation}
The accuracy term $Q$ combines Jaccard similarity, F1, exact match, and separate F1 scores for medication additions and removals relative to $M_0$. The knowledge term evaluates agreement with patient-specific treatment rules. For rule-based rewards, $\varphi_{\mathrm{know}}(M)$ is proportional to $K(M)$ in~(\ref{eq:knowledge_score}). The safety term imposes a fixed penalty if $M$ contains at least one known interacting pair. Cohort-specific reward weights control the contributions of the knowledge and safety terms. The target-dependent utility is evaluated exclusively during training.

\emph{Stepwise Reward Assignment.} The contribution of an individual edit is measured by the utility difference between consecutive prescription states:
\begin{equation}
\Delta\varphi_{i,t}=\varphi(s_{i,t+1})-\varphi(s_{i,t}).
\label{eq:stepwise_feedback}
\end{equation}
Positive and negative utility differences indicate whether an edit improves or reduces prescription utility, respectively. Since \texttt{STOP} terminates revision without modifying the current medication set, its stepwise reward is zero.

\emph{Joint Advantage Estimation.} The terminal reward of trajectory $y_i$ is defined as the net utility gain $R_i=\varphi(s_{i,T_i})-\varphi(s_{i,0})$. Following GRPO~\cite{shao2024deepseekmath}, we normalize the terminal rewards of trajectories sampled from the same initial prescription to obtain the relative outcome-level advantage for each trajectory:
\begin{equation}
A_i^{\mathrm{out}}=\frac{R_i-\bar R}{\max(\sigma_R,\epsilon)}.
\label{eq:trajectory_advantage}
\end{equation}
Here, $\bar R$ and $\sigma_R$ denote the group mean and population standard deviation of terminal rewards, respectively. We combine the outcome-level advantage with the local utility difference to obtain the joint advantage for decision $t$ in trajectory $i$:
\begin{equation}
A_{i,t}^{\mathrm{joint}}=A_i^{\mathrm{out}}+\beta\Delta\varphi_{i,t},
\label{eq:joint_advantage}
\end{equation}
where $\beta$ controls the contribution of stepwise feedback. The shared outcome advantage captures the relative quality of the complete trajectory, while the local utility difference distinguishes the contributions of individual edits. \texttt{STOP} therefore receives only the outcome-level advantage.

\emph{Policy Optimization.} For each sampled action, let $\rho=\pi_\theta(a_{i,t}\mid s_{i,t})/\pi_{\theta_{\mathrm{old}}}(a_{i,t}\mid s_{i,t})$ denote the policy probability ratio. For numerical stability, the log ratio is clipped to $[-10,10]$ before exponentiation. With $A=A_{i,t}^{\mathrm{joint}}$ and $\bar\rho=\operatorname{clip}(\rho,0.9,1.1)$, the clipped surrogate is $L_{i,t}^{\mathrm{clip}}=\min(\rho A,\bar\rho A)$. We optimize the revision policy by combining the clipped surrogate objective with KL regularization and entropy maximization in the following Stepwise GRPO loss:
\begin{equation}
\mathcal L_{\mathrm{GRPO}}=\frac{1}{KT_{\max}}\sum_{i=1}^{K}\sum_{t=0}^{T_i-1}
\bigl[-L_{i,t}^{\mathrm{clip}}+\lambda_{\mathrm{KL}}D_{i,t}-\lambda_{\mathrm H}H_{i,t}\bigr].
\label{eq:clipped_surrogate}
\end{equation}
Here, $D_{i,t}$ denotes the KL divergence from the trainable policy to the fixed reference policy at state $s_{i,t}$, and $H_{i,t}$ denotes the entropy of the trainable policy. The coefficients $\lambda_{\mathrm{KL}}$ and $\lambda_{\mathrm H}$ control policy regularization and exploration, respectively. $T_{\max}$ is the maximum number of decisions per trajectory, and only valid decisions contribute to the loss.

\subsection{Recommendation}
At inference, beam search expands valid editing actions from $M_0$ under the optimized policy $\pi_\theta$. Each completed trajectory is assigned a length-normalized cumulative log-probability. Candidate ranking can further incorporate knowledge agreement or learned ranking scores. When terminal DDI screening is applied, prescriptions containing known interacting pairs are excluded from selection. For balanced evaluation, a change gate determines whether to retain $M_0$ or accept the proposed revision. Comparing the selected prescription $M^*$ with the source prescription $M_0$ identifies the recommended additions $M^*\setminus M_0$ and removals $M_0\setminus M^*$.

%% file: sections/experiments_v3.tex
\newcommand{\kstRuleWidths}{%
  \setlength{\heavyrulewidth}{1.5pt}%
  \setlength{\lightrulewidth}{0.5pt}%
  \setlength{\cmidrulewidth}{0.3pt}%
}
\newcommand{\kstTableStyle}{%
  \centering\footnotesize
  \kstRuleWidths
  \renewcommand{\arraystretch}{1.08}%
  \setlength{\tabcolsep}{3.5pt}%
}
\newcommand{\kstGroupRule}{\specialrule{\lightrulewidth}{0.8pt}{0.8pt}}

\newlength{\kstNaturalWidth}
\newcommand{\kstWideTable}[2]{%
  \begingroup
  \setlength{\tabcolsep}{0pt}%
  \settowidth{\kstNaturalWidth}{#2}%
  \setlength{\tabcolsep}{\dimexpr(\linewidth-\kstNaturalWidth)/#1\relax}%
  #2%
  \endgroup
}

\newcommand{\kstPanel}[1]{%
  \IfFileExists{#1}{\includegraphics[width=\linewidth]{#1}}{%
    \fbox{\parbox[c][0.23\linewidth][c]{\dimexpr\linewidth-2\fboxsep-2\fboxrule\relax}{%
    \centering\scriptsize\ttfamily\detokenize{#1}}}}}

\setcounter{dbltopnumber}{3}
\renewcommand{\dbltopfraction}{0.65}
\begin{figure*}[t]
    \centering
    \begin{minipage}[b]{0.33\textwidth}
        \centering
        \includegraphics[width=\linewidth]
        {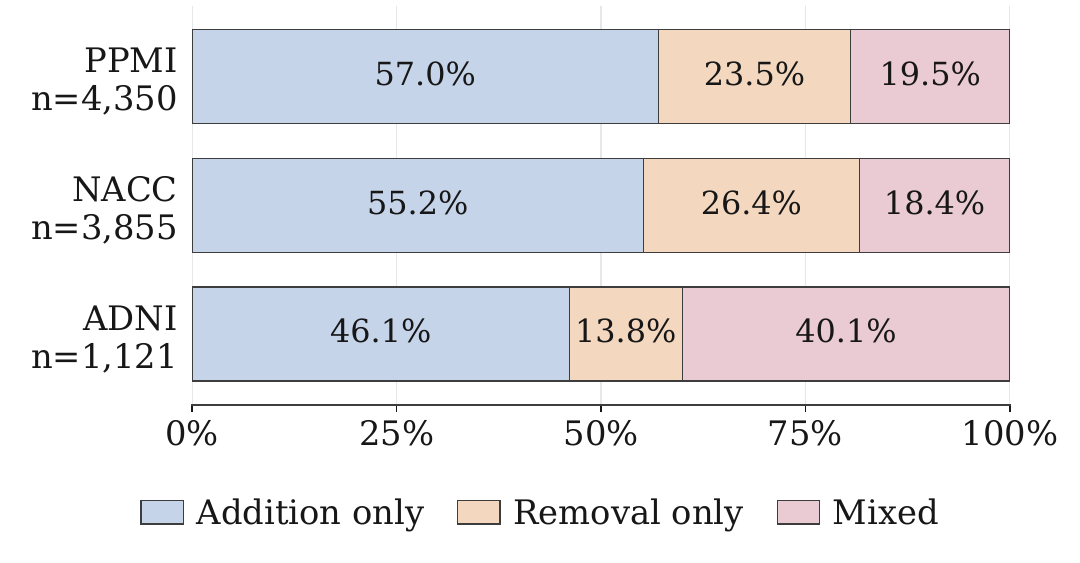}
        \par\smallskip
        {\footnotesize (a) Medication Adjustment Types}
    \end{minipage}\hfill
    \begin{minipage}[b]{0.33\textwidth}
        \centering
        \includegraphics[width=\linewidth]
        {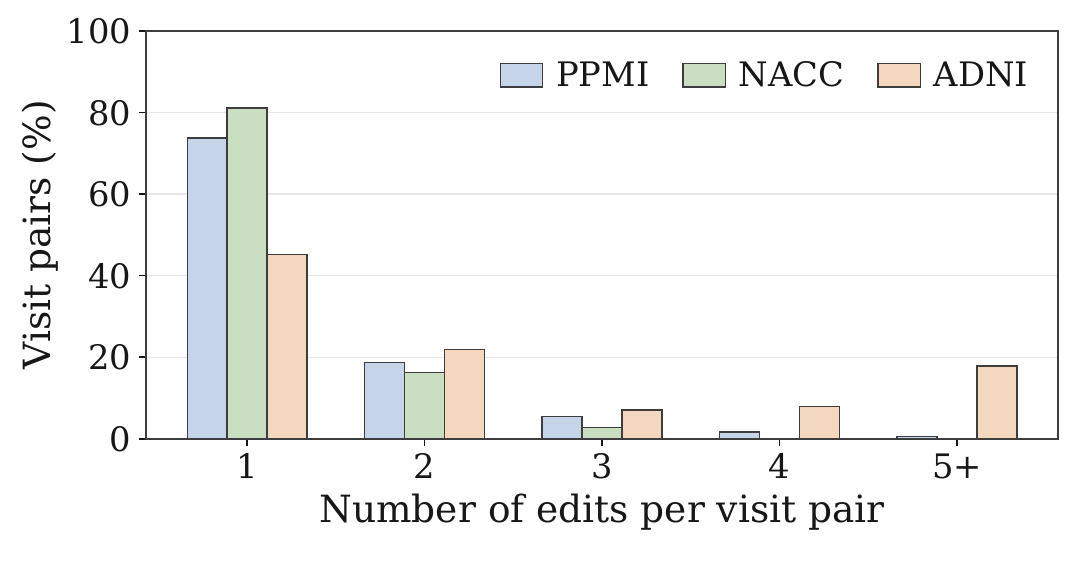}
        \par\smallskip
        {\footnotesize (b) Edit Complexity}
    \end{minipage}\hfill
    \begin{minipage}[b]{0.33\textwidth}
        \centering
        \includegraphics[width=\linewidth]
        {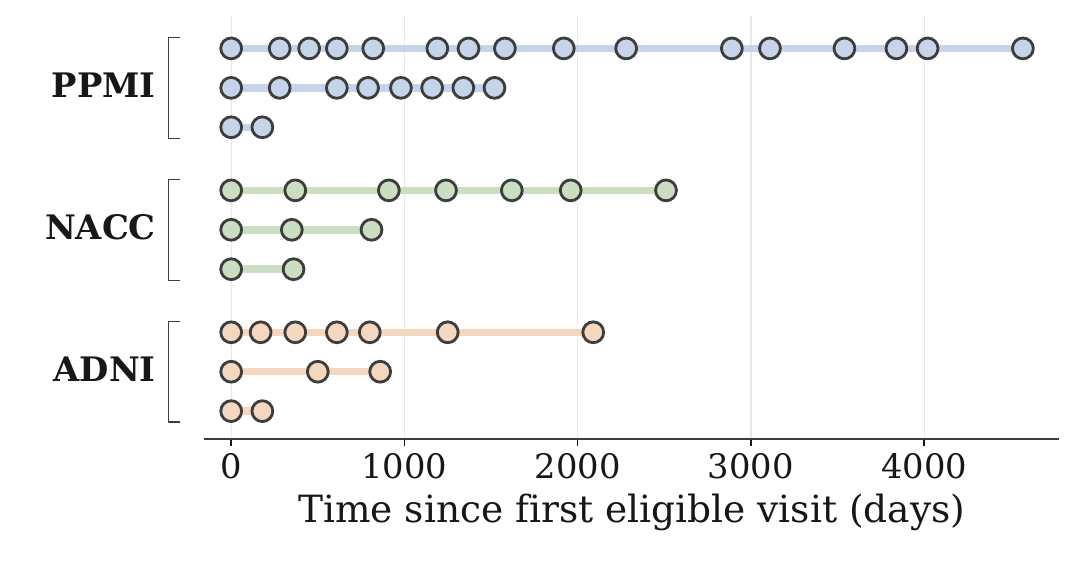}
        \par\smallskip
        {\footnotesize (c) Longitudinal Patient Trajectories}
    \end{minipage}
    \caption{Overview of the longitudinal study cohorts.
    (a) Distribution of medication adjustment types.
    (b) Prescription editing complexity in the training cohorts.
    (c) Schematic longitudinal patient trajectories with
    illustrative visit markers and time intervals.}
    \label{fig:kst-cohorts}
\end{figure*}

\section{Experiments}
\label{sec:experiments}

\subsection{Datasets}
\label{sec:datasets}

We evaluated SCORE on three longitudinal cohorts: PPMI~\cite{marek2018ppmi}, NACC~\cite{beekly2007nacc}, and ADNI~\cite{aisen2024clinical}. PPMI provides motor and nonmotor assessments and PD severity measures~\cite{kim2021pdrl}, whereas NACC and ADNI provide cognitive, clinical, and treatment information for AD-related populations~\cite{zuliani2026nacc,schneider2011adni}. Repeated clinical assessments and medication records were used to construct source--target pairs for prescription revision. After cohort-specific medication mapping and eligibility filtering, the medication vocabularies comprised 20 drugs in PPMI and eight each in NACC and ADNI.

For each sample, the model receives longitudinal clinical observations and medication records from up to eight visits through the source visit. The target is the medication set at the first subsequent visit with a recorded prescription change; later visits are used only to identify this target. NACC and ADNI samples with empty source or target prescriptions were excluded. Fig.~\ref{fig:kst-cohorts} illustrates medication adjustment types, prescription editing complexity, and longitudinal follow-up patterns across the three cohorts.

We partitioned each cohort into patient-disjoint training, development, and test sets. Table~\ref{tab:dataset_statistics} summarizes cohort sizes, medication vocabularies, and follow-up characteristics.

\begin{table}[!t]
\caption{Characteristics of the Longitudinal Study Cohorts}
\label{tab:dataset_statistics}
\kstTableStyle
\begin{tabular*}{\linewidth}{@{\extracolsep{\fill}}lrrr@{}}
\toprule
Characteristics & PPMI & NACC & ADNI \\
\midrule
Disease & PD & AD-related & AD-related \\
Medication vocabulary & 20 & 8 & 8 \\
Training patients & 574 & 1,865 & 511 \\
Training pairs & 4,350 & 3,855 & 1,121 \\
Development pairs & 555 & 670 & 172 \\
\midrule
\multicolumn{4}{@{}l}{\textit{Balanced evaluation}} \\
Visit pairs & 406 & 1,466 & 140 \\
Changed / Stable & 203 / 203 & 733 / 733 & 70 / 70 \\
\midrule
\multicolumn{4}{@{}l}{\textit{Exact-next-change evaluation}} \\
Visit pairs & 555 & 1,355 & 76 \\
\bottomrule
\end{tabular*}
\end{table}

\subsection{Evaluation Metrics}
\label{sec:metrics}

We used two complementary evaluation settings: balanced evaluation, with equal numbers of changed and stable visits, to assess revision detection and treatment continuity; and exact-next-change evaluation, which predicts the medication set at the first subsequent visit with a recorded prescription change.

Prescription accuracy was evaluated using Jaccard, precision, 
recall, F1, and Exact across all evaluated visits 
and those with recorded prescription changes. To assess medication 
revision performance, precision, recall, F1, and Jaccard were 
computed separately for \texttt{ADD} and \texttt{REMOVE} operations. 
Counts from both edit directions were pooled to derive micro-averaged Change-F1 and Change-Jaccard, while Change Recall quantified change detection under balanced evaluation. In the mixed-change analysis, Edit-P measured precision across all predicted edits. Edit-P and REMOVE-F1 were computed by pooling edit counts within each cohort and random seed, whereas Change-F1 
was averaged across individual visits.

Medication safety was assessed using the mean fraction of known interacting drug pairs in predicted prescriptions (DDI rate) and the mean number of recommended medications (\# of Drugs). For multi-seed runs, we report means and standard deviations across seeds. Paired 95\% CIs were obtained using a cluster bootstrap that resampled patients together with all their visits.

\subsection{Baselines}
\label{sec:baselines}

We compared SCORE with 18 representative baselines. COPY retains the source prescription, while LR and ECC perform conventional multilabel prediction~\cite{read2011classifierchains,yang2021safedrug}. Longitudinal approaches include RETAIN~\cite{choi2016retain}, GAMENet~\cite{shang2019gamenet}, MICRON~\cite{yang2021micron}, COGNet~\cite{wu2022cognet}, and ACDNet~\cite{acdnet2024}. We further evaluated LEAP~\cite{zhang2017leap}, SafeDrug~\cite{yang2021safedrug}, DrugRec~\cite{sun2022drugrec}, CRHP~\cite{crhp2026}, DGCL~\cite{dgcl2023}, and KATMed~\cite{katmed2026}, which incorporate structured prediction, medication relationships, or safety constraints. Reinforcement learning baselines include FLAME~\cite{flame2025}, which employs fine-grained feedback for medication recommendation, and three K-TGRPO variants~\cite{shao2024deepseekmath} built upon RETAIN, DrugRec, and ACDNet. We also evaluated retrieval-augmented Qwen3-8B~\cite{lewis2020rag,yang2025qwen3} for candidate prescription selection.

All methods used the same medication vocabulary and source--target pairs within each cohort. For set-based predictors, we derived additions and removals by comparing predicted and source prescriptions.

\begin{table*}[t]
\caption{Medication Recommendation Under Balanced Evaluation}
\label{tab:balanced_results}
\kstTableStyle
\kstWideTable{26}{%
\begin{tabular}{l|rrrr|rrrr|rrrr}
\toprule
Method & \multicolumn{4}{c|}{PPMI} & \multicolumn{4}{c|}{NACC} & \multicolumn{4}{c}{ADNI} \\
\cmidrule(lr){2-5}\cmidrule(lr){6-9}\cmidrule(lr){10-13}
 & Jaccard & Recall & F1 & Exact & Jaccard & Recall & F1 & Exact & Jaccard & Recall & F1 & Exact \\
\midrule
COPY & \underline{0.7506} & \underline{0.8073} & \underline{0.8165} & \underline{0.5000} & 0.7131 & 0.7749 & 0.7847 & 0.5000 & 0.5869 & 0.6024 & 0.6150 & 0.5000 \\
LR & \underline{0.7506} & \underline{0.8073} & \underline{0.8165} & \underline{0.5000} & 0.7169 & 0.7784 & 0.7870 & 0.5095 & 0.5798 & 0.5952 & 0.6079 & 0.4929 \\
ECC & \underline{0.7506} & \underline{0.8073} & \underline{0.8165} & \underline{0.5000} & 0.7171 & 0.7793 & 0.7872 & 0.5098 & 0.5798 & 0.5952 & 0.6079 & 0.4929 \\
\kstGroupRule
RETAIN & 0.7478 & 0.8042 & 0.8135 & 0.4984 & 0.7136 & 0.7747 & 0.7849 & 0.5020 & 0.5929 & 0.6083 & 0.6198 & 0.5095 \\
GAMENet & 0.7501 & 0.8064 & 0.8161 & 0.4992 & 0.7130 & 0.7730 & 0.7841 & 0.5018 & 0.5948 & 0.6095 & 0.6217 & 0.5119 \\
MICRON & 0.7495 & 0.8060 & 0.8155 & 0.4992 & 0.7138 & 0.7746 & 0.7851 & 0.5020 & 0.5798 & 0.5952 & 0.6079 & 0.4929 \\
COGNet & 0.7492 & 0.8058 & 0.8154 & 0.4984 & \underline{0.7212} & \underline{0.7862} & \underline{0.7901} & \underline{0.5175} & 0.5833 & 0.5988 & 0.6102 & 0.5000 \\
\kstGroupRule
LEAP & \underline{0.7506} & \underline{0.8073} & \underline{0.8165} & \underline{0.5000} & 0.7188 & 0.7817 & 0.7884 & 0.5134 & 0.5845 & 0.6000 & 0.6126 & 0.4976 \\
SafeDrug & 0.7482 & 0.8048 & 0.8139 & 0.4984 & 0.7127 & 0.7739 & 0.7841 & 0.5009 & 0.5940 & 0.6095 & 0.6221 & 0.5071 \\
DrugRec & 0.7477 & 0.8028 & 0.8133 & 0.4975 & 0.7145 & 0.7752 & 0.7851 & 0.5050 & 0.5917 & 0.6071 & 0.6174 & 0.5119 \\
\kstGroupRule
ACDNet & 0.7477 & 0.8040 & 0.8133 & 0.4975 & 0.7109 & 0.7750 & 0.7827 & 0.4984 & \underline{0.5968} & 0.6155 & \underline{0.6233} & \underline{0.5143} \\
CRHP & 0.7425 & 0.7975 & 0.8077 & 0.4951 & 0.7126 & 0.7744 & 0.7843 & 0.5000 & 0.5933 & 0.6167 & 0.6198 & 0.5119 \\
DGCL & 0.7495 & 0.8060 & 0.8155 & 0.4992 & 0.7119 & 0.7809 & 0.7838 & 0.4986 & 0.5869 & 0.6048 & 0.6150 & 0.5000 \\
KATMed & 0.7458 & 0.8008 & 0.8117 & 0.4967 & 0.7111 & 0.7763 & 0.7831 & 0.4977 & 0.5911 & \underline{0.6179} & 0.6171 & 0.5119 \\
\kstGroupRule
FLAME & 0.7498 & 0.8061 & 0.8158 & \underline{0.5000} & 0.7148 & 0.7773 & 0.7866 & 0.5014 & 0.5869 & 0.6024 & 0.6150 & 0.5000 \\
ACDNet + K-TGRPO & 0.7496 & 0.8068 & 0.8158 & 0.4984 & 0.7151 & 0.7793 & 0.7865 & 0.5030 & 0.5940 & 0.6095 & 0.6206 & 0.5119 \\
RETAIN + K-TGRPO & 0.7490 & 0.8051 & 0.8155 & 0.4951 & 0.7185 & 0.7858 & 0.7893 & 0.5082 & 0.5782 & 0.5964 & 0.6067 & 0.4905 \\
DrugRec + K-TGRPO & 0.7494 & 0.8054 & 0.8157 & 0.4975 & 0.7174 & 0.7829 & 0.7883 & 0.5068 & 0.5833 & 0.5988 & 0.6110 & 0.4976 \\
\kstGroupRule
\rowcolor{gray!12} SCORE & \textcolor{red}{\textbf{0.7737}} & \textcolor{red}{\textbf{0.8609}} & \textcolor{red}{\textbf{0.8343}} & \textcolor{red}{\textbf{0.5517}} & \textcolor{red}{\textbf{0.7409}} & \textcolor{red}{\textbf{0.8607}} & \textcolor{red}{\textbf{0.8110}} & \textcolor{red}{\textbf{0.5348}} & \textcolor{red}{\textbf{0.6163}} & \textcolor{red}{\textbf{0.6393}} & \textcolor{red}{\textbf{0.6392}} & \textcolor{red}{\textbf{0.5452}} \\
\bottomrule
\end{tabular}%
}
\end{table*}

\begin{figure*}[t]
    \centering

    \begin{minipage}[b]{0.24\textwidth}
        \centering
        \includegraphics[width=\linewidth]{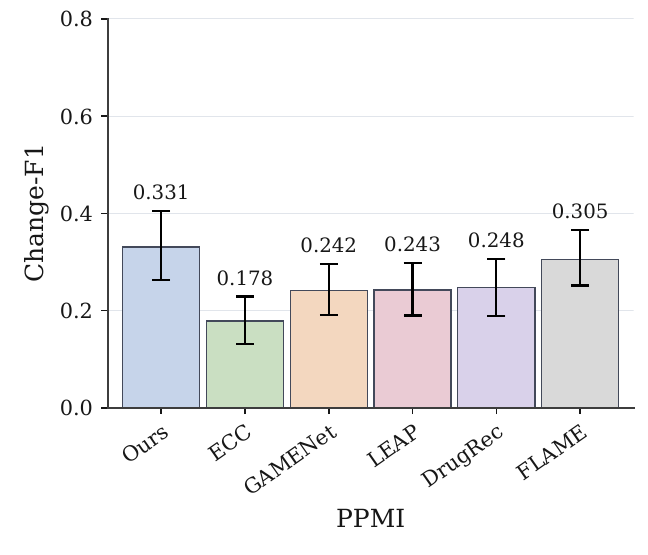}
        \par\smallskip
        {\footnotesize (a) PPMI}
    \end{minipage}\hfill
    \begin{minipage}[b]{0.24\textwidth}
        \centering
        \includegraphics[width=\linewidth]{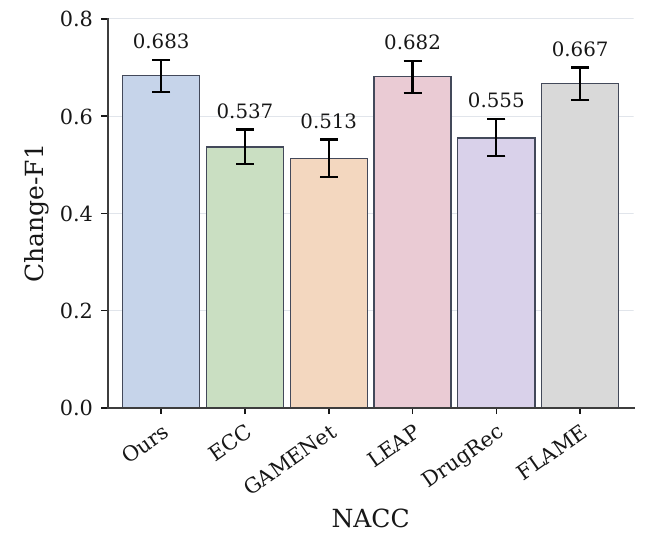}
        \par\smallskip
        {\footnotesize (b) NACC}
    \end{minipage}\hfill
    \begin{minipage}[b]{0.24\textwidth}
        \centering
        \includegraphics[width=\linewidth]{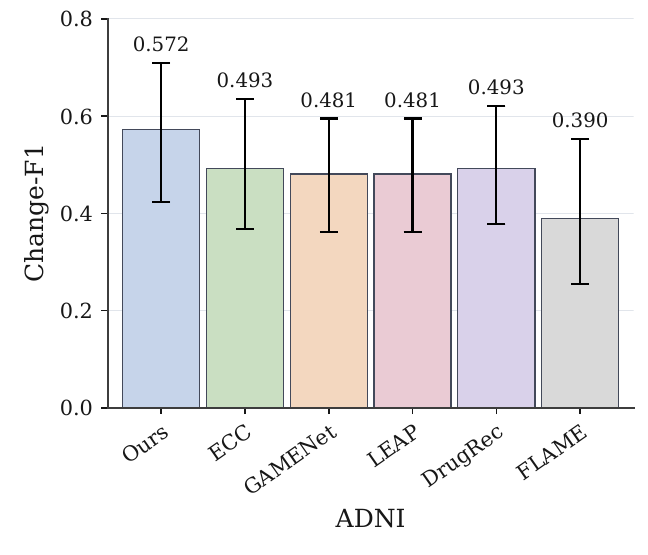}
        \par\smallskip
        {\footnotesize (c) ADNI}
    \end{minipage}\hfill
    \begin{minipage}[b]{0.24\textwidth}
        \centering
        \includegraphics[width=\linewidth]{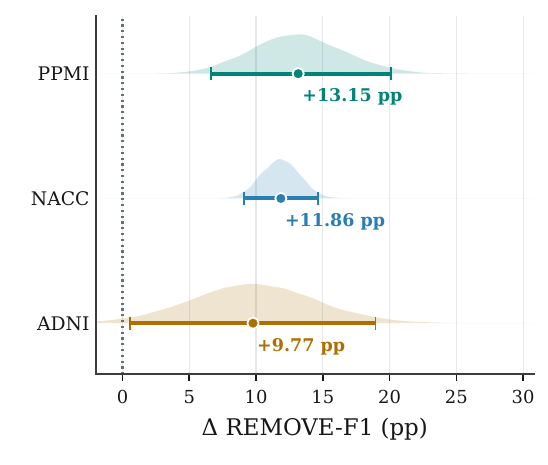}
        \par\smallskip
        {\footnotesize (d) $\Delta$ Remove-F1 (pp)}
    \end{minipage}

    \caption{Medication revision performance across three cohorts. (a--c) Visit-level mean Change-F1 on PPMI, NACC, and ADNI, respectively. (d) Paired differences in REMOVE-F1 (percentage points) relative to LR in PPMI and ADNI and DrugRec in NACC.}
    \label{fig:revision_performance}
\end{figure*}

\subsection{Implementation Details}
\label{sec:implementation}

We trained SCORE independently on each cohort using supervised initialization followed by GRPO. The action-prediction network employed 256- and 128-unit hidden layers with layer normalization and GELU activations.

\textbf{Training configuration.} Supervised initialization used AdamW~\cite{loshchilov2019adamw} for six epochs with a learning rate of $3\times10^{-4}$. GRPO then optimized the initialized policy for three epochs with a learning rate of $8\times10^{-5}$. The old policy sampled eight revision trajectories per source-visit sample, with up to four medication edits followed by STOP. We set the stepwise feedback weight to $\beta=1$, the clipping parameter to 0.1, the KL coefficient to 0.08, and the entropy coefficient to 0.006.

\textbf{Knowledge and safety configuration.} We evaluated retrieved medical knowledge during inference and knowledge-based rewards during GRPO. Each cohort used a dedicated DDI graph. Prescriptions containing one or more known interacting drug pairs received a single fixed penalty during training. We varied the DDI penalty weight to examine the trade-off between prescription agreement and interaction risk and evaluated the effect of terminal DDI screening on candidate selection during inference.

\textbf{Inference and evaluation.} We used beam search with a width of 10 and ranked candidate trajectories by policy path scores and medical knowledge. Terminal DDI screening excluded prescriptions containing known interacting pairs. We used the development set for model selection and threshold calibration. For fixed-budget comparisons, we initialized GRPO from the sixth supervised epoch and evaluated the policy after three GRPO epochs. In three-seed comparisons, we paired results by seed across methods.

\subsection{Overall Performance}
\label{sec:overall_performance}

\begin{table*}[t]
\caption{Medication Recommendation Under Exact-Next-Change Evaluation}
\label{tab:next_change_results}
\kstTableStyle
\kstWideTable{26}{%
\begin{tabular}{l|rrrr|rrrr|rrrr}
\toprule
Method & \multicolumn{4}{c|}{PPMI} & \multicolumn{4}{c|}{NACC} & \multicolumn{4}{c}{ADNI} \\
\cmidrule(lr){2-5}\cmidrule(lr){6-9}\cmidrule(lr){10-13}
 & Jaccard & Recall & F1 & Exact & Jaccard & Recall & F1 & Exact & Jaccard & Recall & F1 & Exact \\
\midrule
COPY & 0.5468 & 0.6679 & 0.6854 & 0.0000 & 0.4371 & 0.6043 & 0.5840 & 0.0000 & 0.4132 & 0.5075 & 0.5496 & 0.0000 \\
LR & \underline{0.5722} & 0.7118 & \underline{0.7011} & 0.1171 & 0.6571 & 0.7898 & 0.7200 & 0.4819 & \underline{0.5452} & \textcolor{red}{\textbf{0.7487}} & \underline{0.6426} & 0.2632 \\
ECC & 0.5651 & \underline{0.7199} & 0.6950 & 0.1063 & 0.6664 & 0.8462 & 0.7418 & 0.4502 & 0.5287 & \underline{0.7158} & 0.6211 & \underline{0.2763} \\
\kstGroupRule
RETAIN & 0.5515 & 0.6878 & 0.6819 & 0.1063 & 0.6780 & \underline{0.8490} & 0.7525 & 0.4664 & 0.4987 & 0.6873 & 0.6097 & 0.2368 \\
GAMENet & 0.5191 & 0.6251 & 0.6464 & 0.1117 & 0.6726 & \textcolor{red}{\textbf{0.8603}} & 0.7496 & 0.4517 & 0.4987 & 0.6873 & 0.6097 & 0.2368 \\
MICRON & 0.5513 & 0.6739 & 0.6807 & 0.1243 & 0.6811 & 0.8285 & 0.7464 & 0.4974 & 0.5096 & 0.6741 & 0.6163 & 0.2500 \\
COGNet & 0.5112 & 0.6239 & 0.6418 & 0.1261 & 0.6877 & 0.7336 & 0.7184 & 0.6074 & 0.4987 & 0.6873 & 0.6097 & 0.2368 \\
\kstGroupRule
LEAP & 0.5401 & 0.6590 & 0.6667 & 0.1387 & 0.6818 & 0.7188 & 0.7089 & 0.6133 & 0.4987 & 0.6873 & 0.6097 & 0.2368 \\
SafeDrug & 0.3591 & 0.5674 & 0.4935 & 0.0360 & 0.6330 & 0.8309 & 0.7185 & 0.4000 & 0.4987 & 0.6873 & 0.6097 & 0.2368 \\
DrugRec & 0.5410 & 0.6751 & 0.6695 & 0.1171 & 0.6894 & 0.8421 & \underline{0.7564} & 0.4974 & 0.4965 & 0.5754 & 0.5812 & \underline{0.2763} \\
\kstGroupRule
ACDNet & 0.5439 & 0.6644 & 0.6680 & 0.1363 & 0.6452 & 0.8039 & 0.7137 & 0.4453 & 0.4983 & 0.6617 & 0.5925 & 0.2544 \\
CRHP & 0.5234 & 0.6670 & 0.6459 & 0.1327 & 0.6518 & 0.8200 & 0.7233 & 0.4401 & 0.4814 & 0.6654 & 0.5757 & 0.2237 \\
DGCL & 0.5177 & 0.6390 & 0.6440 & 0.1183 & 0.6292 & 0.8335 & 0.7102 & 0.3850 & 0.5001 & 0.6895 & 0.6110 & 0.2368 \\
KATMed & 0.5485 & 0.6866 & 0.6747 & 0.1291 & 0.6541 & 0.8345 & 0.7280 & 0.4367 & 0.5133 & 0.6829 & 0.6135 & 0.2675 \\
\kstGroupRule
FLAME & 0.5286 & 0.6264 & 0.6476 & \underline{0.2198} & 0.6546 & 0.6865 & 0.6863 & 0.5697 & 0.4132 & 0.5075 & 0.5496 & 0.0000 \\
ACDNet + K-TGRPO & 0.5486 & 0.6602 & 0.6733 & 0.1363 & 0.6405 & 0.7911 & 0.7054 & 0.4512 & 0.4872 & 0.6433 & 0.5821 & 0.2412 \\
RETAIN + K-TGRPO & 0.5564 & 0.6880 & 0.6835 & 0.1261 & 0.6905 & 0.7643 & 0.7318 & 0.5771 & 0.5049 & 0.7026 & 0.6166 & 0.2325 \\
DrugRec + K-TGRPO & 0.5456 & 0.6921 & 0.6694 & 0.1453 & \underline{0.7002} & 0.7461 & 0.7319 & \underline{0.6138} & 0.4906 & 0.6741 & 0.6002 & 0.2325 \\
\kstGroupRule
\rowcolor{gray!12} SCORE & \textcolor{red}{\textbf{0.6082}} & \textcolor{red}{\textbf{0.7204}} & \textcolor{red}{\textbf{0.7170}} & \textcolor{red}{\textbf{0.2505}} & \textcolor{red}{\textbf{0.7310}} & 0.8124 & \textcolor{red}{\textbf{0.7727}} & \textcolor{red}{\textbf{0.6171}} & \textcolor{red}{\textbf{0.6697}} & \textcolor{red}{\textbf{0.7487}} & \textcolor{red}{\textbf{0.7224}} & \textcolor{red}{\textbf{0.5395}} \\
\bottomrule
\end{tabular}%
}
\end{table*}

\subsubsection{Overall Prescription Prediction}
SCORE led all three cohorts in Jaccard similarity, F1 score, and exact match rate under both settings (Tables~\ref{tab:balanced_results} and~\ref{tab:next_change_results}). Compared with the strongest baseline in each cohort, SCORE improved Jaccard by 2.31, 1.97, and 1.95 percentage points in PPMI, NACC, and ADNI, respectively, under balanced evaluation.

Under exact-next-change evaluation, the corresponding gains increased to 3.60, 3.08, and 12.45 percentage points. SCORE also achieved the highest recall in PPMI, matched LR in ADNI, and ranked below GAMENet in NACC. Overall, SCORE showed more consistent improvements in complete prescription agreement than in medication recall.

\begin{figure}[!b]
    \centering
    \includegraphics[width=0.9\columnwidth]{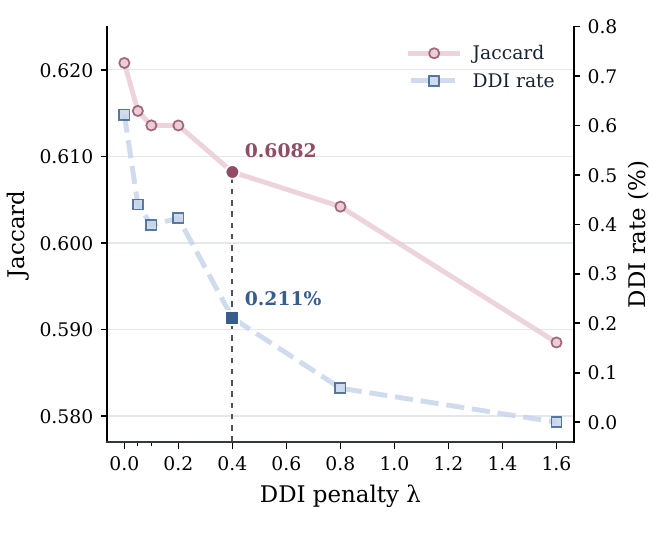}
    \caption{Accuracy--safety trade-off across DDI penalty weights. The left and right axes show Jaccard similarity and pooled drug-pair DDI rate (\%), respectively. We highlight \mbox{\(\lambda=0.4\)}.}
    \label{fig:ddi_tradeoff}
\end{figure}

\subsubsection{Directional Medication Revision}
Fig.~\ref{fig:revision_performance}(a--c) shows visit-level mean Change-F1 scores of 0.331, 0.683, and 0.572 for SCORE in PPMI, NACC, and ADNI, respectively. In NACC, SCORE and LEAP scored 0.683 and 0.682, respectively. The edit-level results help explain these cohort differences. In PPMI, the larger recall gain occurred for removals rather than additions. NACC showed a similar distinction in F1: SCORE's micro-averaged REMOVE-F1 was 47.07\%, compared with 24.34\% for DrugRec, while ADD-F1 reached 78.13\%. Thus, the benefit of structured revision is particularly apparent when identifying medications to remove from an existing regimen.

Fig.~\ref{fig:revision_performance}(d) shows that SCORE improved REMOVE-F1 over LR in PPMI and ADNI and over DrugRec in NACC by 9.77--13.15 percentage points. The paired 95\% CIs excluded zero in all three cohorts, supporting consistent improvements in medication removal prediction.

\subsubsection{Changed-Visit Performance}
We further examined recommendation performance for visits with observed prescription changes. SCORE outperformed KATMed in both Changed Jaccard and Changed F1 in ADNI. In NACC, SCORE achieved a Change Recall of 36.97\%, with a Jaccard of 57.82\% among visits requiring prescription revision.

\begin{figure*}[t]
\centering
\begin{minipage}[t]{0.325\textwidth}
\centering\vspace{0pt}
\parbox[c][0.84\linewidth][c]{\linewidth}{\centering
\includegraphics[width=\linewidth,height=0.84\linewidth,keepaspectratio]{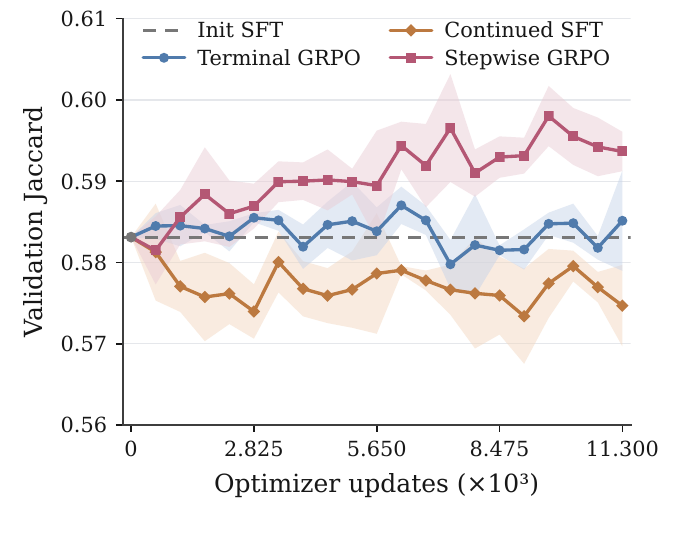}}
\par\smallskip{\footnotesize \textbf{(a)} Development-set Jaccard\par}
\end{minipage}\hfill
\begin{minipage}[t]{0.325\textwidth}
\centering\vspace{0pt}
\parbox[c][0.84\linewidth][c]{\linewidth}{\centering
\includegraphics[width=\linewidth,height=0.84\linewidth,keepaspectratio]{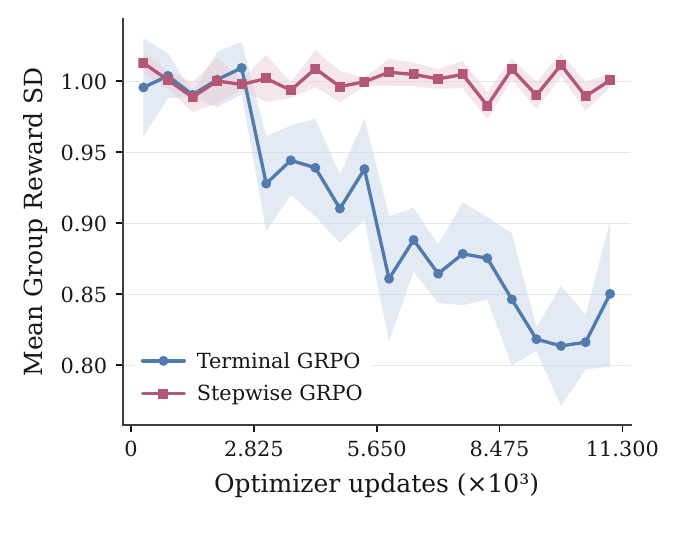}}
\par\smallskip{\footnotesize \textbf{(b)} Within-group reward standard deviation\par}
\end{minipage}\hfill
\begin{minipage}[t]{0.325\textwidth}
\centering\vspace{0pt}
\parbox[c][0.84\linewidth][c]{\linewidth}{\centering
\includegraphics[width=\linewidth,height=0.84\linewidth,keepaspectratio]{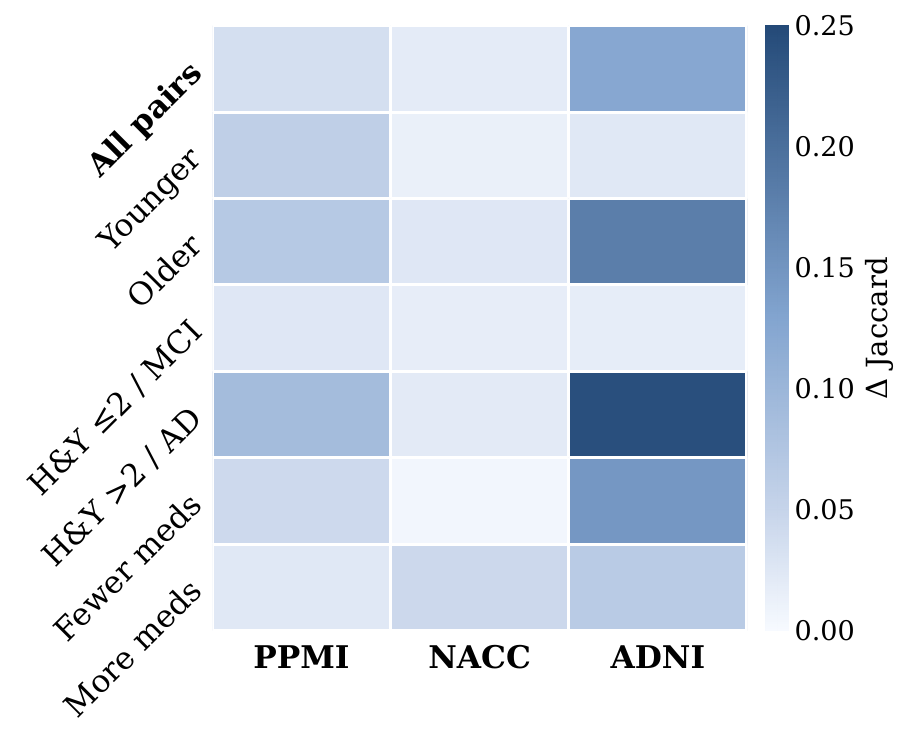}}
\par\smallskip{\footnotesize \textbf{(c)} Clinical subgroup analysis\par}
\end{minipage}
\caption{Training dynamics and clinical subgroup analysis. (a) Development-set Jaccard in PPMI under matched optimizer-update budgets, with Initial SFT shown as the dashed reference. (b) Within-group reward standard deviation normalized to the first-epoch mean of each method in PPMI. (c) Mean paired $\Delta$Jaccard by age, disease stage or diagnosis, and medication burden in PPMI, NACC, and ADNI.}
\label{fig:training_dynamics}
\end{figure*}

\subsubsection{Accuracy--Safety Trade-off}
Fig.~\ref{fig:ddi_tradeoff} shows the DDI rate averaged over three seeds. For each seed, we computed the percentage of predicted unordered drug-pair occurrences flagged as interactions. Prescriptions with fewer than two drugs contribute no pairs. At \(\lambda=0.4\), the DDI rate was 0.211\%. 

Terminal-screening comparisons fixed the candidate pool and pre-screening scores within each cohort. Both ADNI arms used atomic substitutions and the source-regimen prior. Screening eliminated flagged pairs in both cohorts while preserving Jaccard in NACC and improving it in ADNI.

\begin{table*}[t]
\caption{Ablation on Knowledge Enhancement (DDI Rates Reported as Fractions)}
\label{tab:knowledge_ablation}
\kstTableStyle
\kstWideTable{26}{%
\begin{tabular}{cc|cccc|cccc|cccc}
\toprule
\multicolumn{2}{c|}{Knowledge Enhancement} & \multicolumn{4}{c|}{PPMI} & \multicolumn{4}{c|}{NACC} & \multicolumn{4}{c}{ADNI} \\
\cmidrule(lr){1-2}\cmidrule(lr){3-6}\cmidrule(lr){7-10}\cmidrule(lr){11-14}
RAG & Reward & Jaccard $\uparrow$ & F1 $\uparrow$ & Recall $\uparrow$ & DDI $\downarrow$ & Jaccard $\uparrow$ & F1 $\uparrow$ & Recall $\uparrow$ & DDI $\downarrow$ & Jaccard $\uparrow$ & F1 $\uparrow$ & Recall $\uparrow$ & DDI $\downarrow$ \\
\midrule
$\times$ & $\times$ & 0.5253 & 0.6406 & 0.6462 & 0.0086 & 0.6562 & 0.6928 & 0.7024 & 0.0021 & 0.5056 & 0.5551 & 0.5794 & 0.0146 \\
$\checkmark$ & $\times$ & \underline{0.5926} & \underline{0.7014} & \underline{0.6992} & 0.0025 & \underline{0.6837} & 0.7119 & 0.7237 & 0.0010 & \underline{0.5608} & \underline{0.6373} & \textcolor{red}{\textbf{0.6654}} & 0.0073 \\
$\times$ & $\checkmark$ & 0.5164 & 0.6355 & 0.6482 & 0.0012 & 0.6763 & \underline{0.7224} & \textcolor{red}{\textbf{0.7719}} & \underline{0.0007} & 0.5132 & 0.5642 & \underline{0.5904} & \underline{0.0044} \\
\kstGroupRule
\rowcolor{gray!12} $\checkmark$ & $\checkmark$ & \textcolor{red}{\textbf{0.6037}} & \textcolor{red}{\textbf{0.7027}} & \textcolor{red}{\textbf{0.7020}} & \textcolor{red}{\textbf{0.0010}} & \textcolor{red}{\textbf{0.6933}} & \textcolor{red}{\textbf{0.7272}} & \underline{0.7691} & \textcolor{red}{\textbf{0.0003}} & \textcolor{red}{\textbf{0.5667}} & \textcolor{red}{\textbf{0.6505}} & \textcolor{red}{\textbf{0.6654}} & \textcolor{red}{\textbf{0.0029}} \\
\bottomrule
\end{tabular}%
}
\end{table*}

\begin{table*}[!t]
\caption{Ablation on Structured Prescription Revision}
\label{tab:structured_edit_ablation}
\kstTableStyle
\begin{tabular*}{\linewidth}{@{\extracolsep{\fill}}lcrrrrrr@{}}
\toprule
Cohort & Structured Edit & Jaccard $\uparrow$ & F1 $\uparrow$ & Recall $\uparrow$ & REMOVE-P $\uparrow$ & \# of Drugs & Abs.\ Bias $\downarrow$ \\
\midrule
\multirow{2}{*}{PPMI} & $\times$ & 0.5119 & 0.6245 & 0.5837 & 0.3975 & 1.8956 & 0.6222 \\
 & $\checkmark$ & \textbf{0.5662} & \textbf{0.6740} & \textbf{0.6981} & \textbf{0.4416} & 2.5415 & \textbf{0.0237} \\
\kstGroupRule
\multirow{2}{*}{NACC} & $\times$ & 0.6762 & 0.7141 & 0.7293 & 0.5499 & 1.6170 & \textbf{0.0266} \\
 & $\checkmark$ & \textbf{0.6833} & \textbf{0.7178} & \textbf{0.7395} & \textbf{0.5547} & 1.6467 & 0.0563 \\
\kstGroupRule
\multirow{2}{*}{ADNI} & $\times$ & 0.5085 & 0.5905 & 0.6211 & 0.2980 & 1.6579 & 0.0921 \\
 & $\checkmark$ & \textbf{0.5731} & \textbf{0.6502} & \textbf{0.6754} & \textbf{0.5512} & 1.7105 & \textbf{0.0395} \\
\bottomrule
\end{tabular*}
\vspace{2pt}
\begin{minipage}{\linewidth}
\footnotesize
\textit{Note:} \# Drugs denotes the mean number of recommended medications.
Abs.\ Bias measures the absolute difference between the predicted and
ground-truth mean medication counts. The ground-truth means are
2.5178, 1.5904, and 1.7500 for PPMI, NACC, and ADNI, respectively.
\end{minipage}
\end{table*}

\subsubsection{Training Dynamics}
Fig.~\ref{fig:training_dynamics}(a) compares development-set Jaccard scores at matched update budgets. Continued SFT fell below the Initial SFT baseline, whereas Terminal GRPO fluctuated around it. Stepwise GRPO progressively improved, surpassing Initial SFT after approximately 5,650 updates and widening its lead over both alternatives toward the end of training. These results suggest that action-level feedback provides additional benefits beyond continued supervised training and terminal-only optimization. As shown in Fig.~\ref{fig:training_dynamics}(b), the within-group standard deviation of trajectory rewards decreased during Terminal GRPO training, whereas Stepwise GRPO maintained reward dispersion close to its initial level throughout optimization.

\subsubsection{Clinical Subgroup Analysis}

Fig.~\ref{fig:training_dynamics}(c) presents paired Jaccard differences across age and medication burden subgroups, with additional stratification by Hoehn--Yahr (H\&Y) stage~\cite{goetz2004hy} in PPMI and diagnosis in NACC and ADNI. The Older consistently exhibited greater improvements across three cohorts, whereas gains across disease stages, diagnostic groups, and burden levels followed specific patterns, highlighting the variation in benefits across distinct clinical profiles.

\subsection{Ablation Study}
\label{sec:ablation}
\vspace{-3pt}
\subsubsection{Knowledge Enhancement}
Table~\ref{tab:knowledge_ablation}  shows that inference-time RAG improved Jaccard across all three cohorts, while training-time knowledge rewards alone improved Jaccard in NACC and ADNI but slightly reduced it in PPMI. Combining both yielded the highest Jaccard and F1 in every cohort and consistently lowered DDI rates relative to RAG alone. In ADNI, shuffling knowledge cards reduced Jaccard below the knowledge-free baseline. Patient-aligned knowledge improved Jaccard by 5.12 percentage points over shuffled knowledge (95\% CI, 0.65–12.46), highlighting the value of aligning retrieved knowledge with individual clinical context.

\FloatBarrier
\subsubsection{Structured Prescription Revision}
Structured editing improved Jaccard, F1, recall, and REMOVE precision over direct set prediction in all three cohorts (Table~\ref{tab:structured_edit_ablation}). The largest gain in REMOVE precision occurred in ADNI, increasing from 0.2980 to 0.5512. Structured editing reduced absolute prescription-size bias from 0.6222 to 0.0237 in PPMI and from 0.0921 to 0.0395 in ADNI. In NACC, the same measure increased from 0.0266 to 0.0563.

\begin{table}[!ht]
\caption{Comparison of Training Strategies for SCORE in the PPMI, NACC, and ADNI Cohorts}
\label{tab:training_strategies}
\kstTableStyle
\begin{tabular*}{\linewidth}{@{\extracolsep{\fill}}lrrr@{}}
\toprule
Training strategy & PPMI & NACC & ADNI \\
\midrule
Initial SFT & 0.5831 & 0.7230 & 0.5980 \\
Continued SFT & 0.5747 & 0.7150 & 0.5905 \\
Terminal GRPO & \underline{0.5851} & \underline{0.7250} & \underline{0.6000} \\
Stepwise GRPO & \textbf{0.5937} & \textbf{0.7328} & \textbf{0.6083} \\
\bottomrule
\end{tabular*}
\end{table}

\begin{table*}[t]
\caption{GRPO Credit Assignment in Mixed Prescription Changes}
\label{tab:mixed_credit}
\kstTableStyle
\begin{tabular*}{\linewidth}{@{\extracolsep{\fill}}l*{9}{r}@{}}
\toprule
& \multicolumn{3}{c}{PPMI} & \multicolumn{3}{c}{NACC} & \multicolumn{3}{c}{ADNI} \\
\cmidrule(lr){2-4} \cmidrule(lr){5-7} \cmidrule(lr){8-10}
GRPO & Edit-P $\uparrow$ & Change-F1 $\uparrow$& Remove-F1 $\uparrow$& Edit-P $\uparrow$& Change-F1 $\uparrow$& Remove-F1 $\uparrow$& Edit-P $\uparrow$& Change-F1 $\uparrow$& Remove-F1 $\uparrow$\\
\midrule
\multicolumn{10}{@{}l@{}}{\textit{Mixed changes ($n=371$)}} \\
Terminal & 0.4544 & 0.2577 & 0.3207 & 0.6622 & 0.4239 & 0.4235 & 0.4286 & 0.2344 & 0.2164 \\
Step-only & 0.4460 & 0.2588 & 0.3120 & 0.6651 & 0.4261 & 0.4183 & \textbf{0.4476} & \textbf{0.2604} & \textbf{0.2553} \\
Stepwise (ours) & \textbf{0.4554} & \textbf{0.2656} & \textbf{0.3266} & \textbf{0.6694} & \textbf{0.4359} & \textbf{0.4590} & 0.4423 & 0.2448 & \textbf{0.2553} \\
\kstGroupRule
\multicolumn{10}{@{}l@{}}{\textit{One-for-one substitutions ($n=282$, subset)}} \\
Terminal & 0.4097 & 0.2596 & 0.3690 & 0.6004 & 0.4078 & 0.3899 & 0.4286 & 0.2344 & 0.2164 \\
Step-only & 0.3919 & 0.2538 & 0.3403 & 0.6045 & 0.4106 & 0.3828 & \textbf{0.4476} & \textbf{0.2604} & \textbf{0.2553} \\
Stepwise (ours) & \textbf{0.4162} & \textbf{0.2682} & \textbf{0.3864} & \textbf{0.6127} & \textbf{0.4218} & \textbf{0.4365} & 0.4423 & 0.2448 & \textbf{0.2553} \\
\bottomrule
\end{tabular*}
\end{table*}

\begin{figure*}[!t]
    \centering    \includegraphics[width=0.4\textwidth]{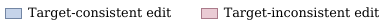}
    \par\vspace{0.5em}

    \begin{minipage}[t]{0.325\textwidth}
        \centering
        \includegraphics[width=\linewidth]{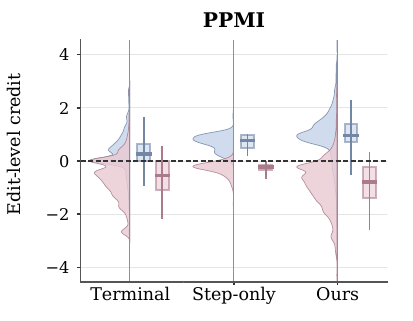}
        \par\smallskip
        {\small (a)}
    \end{minipage}\hfill%
    \begin{minipage}[t]{0.325\textwidth}
        \centering
        \includegraphics[width=\linewidth]{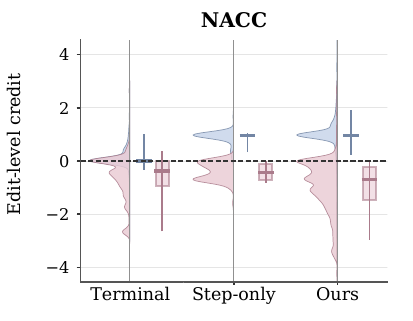}
        \par\smallskip
        {\small (b)}
    \end{minipage}\hfill%
    \begin{minipage}[t]{0.325\textwidth}
        \centering
        \includegraphics[width=\linewidth]{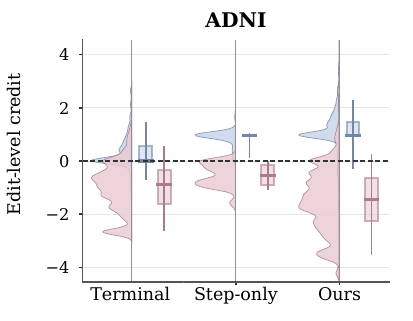}
        \par\smallskip
        {\small (c)}
    \end{minipage}

    \caption{Edit-level credit distributions for the same sampled ADD and REMOVE actions in (a) PPMI, (b) NACC, and (c) ADNI. Edits are grouped by consistency with the recorded target regimen. Terminal uses the trajectory advantage, Step-only uses the change in edit utility, and Ours combines both ($\beta=1$). Each half-violin is scaled to its own peak, and the dashed line marks zero credit.}
    \label{fig:edit_level_credit}
\end{figure*}

\subsubsection{Stepwise Policy Optimization}
Starting from the same supervised initialization, Continued SFT reduced performance across all three cohorts, whereas Terminal GRPO yielded modest improvements (Table~\ref{tab:training_strategies}). Stepwise GRPO further outperformed Terminal GRPO by 0.0086, 0.0078, and 0.0083 in PPMI, NACC, and ADNI, respectively. Together with the training dynamics in Fig.~\ref{fig:training_dynamics}(a), these consistent gains support the use of incremental prescription utility as an additional learning signal for individual editing decisions.

\FloatBarrier
\subsubsection{Credit Assignment in Mixed Prescription Changes}
Stepwise GRPO improved medication removal over both Terminal and
Step-only GRPO, with larger gains in one-for-one substitutions
(Table~\ref{tab:mixed_credit}). For mixed changes, it achieved a
macro-averaged REMOVE-F1 of 0.3470, exceeding Terminal and Step-only
by 2.68 and 1.84 percentage points, respectively. For one-for-one
substitutions, these gains increased to 3.43 and 3.33 percentage
points (95\% CIs: 0.33--7.76 and 1.32--5.51, respectively).
Stepwise GRPO also led on Edit-P and Change-F1 in PPMI and NACC
under both settings. In ADNI, Step-only led on these two metrics
and tied with Stepwise GRPO on REMOVE-F1. The gains in removal
accuracy were accompanied by lower ADD-F1.

Fig.~\ref{fig:edit_level_credit} shows how Stepwise GRPO changes the
credit assigned to the same sampled edits. It retains the separation
between target-consistent and target-inconsistent edits seen with
Step-only feedback, while assigning a wider range of credit values
within each group. Thus, edits with the same target consistency can
receive different credit depending on the outcome of the full
revision trajectory.

%% file: sections/conclusion.tex
\vspace{-4pt}
\section{Conclusion}
\label{sec:conclusion}

SCORE combines patient-aligned medical knowledge, structured prescription editing, and Stepwise GRPO for longitudinal medication recommendation in neurodegenerative diseases. Stepwise GRPO assigns credit to individual edits by combining feedback on the full revision trajectory with changes in utility at each step. Experiments across PPMI, NACC, and ADNI demonstrated consistent improvements in prescription agreement over 18 representative baselines and favorable trade-offs with predicted DDI rates. Ablation analyses supported the contributions of knowledge enhancement, structured editing, and stepwise optimization. SCORE also achieved favorable trade-offs between agreement with recorded prescriptions and predicted drug–drug interaction rates. Future work will extend knowledge and medication coverage and evaluate SCORE in larger independent cohorts and prospective clinical settings.